\documentclass[10pt,twocolumn,letterpaper]{article}

\usepackage[pagenumbers]{cvpr} 

\usepackage{pifont}

\newcommand{\cmark}{\text{\textcolor{ForestGreen}{\ding{51}}}}
\newcommand{\xmark}{\text{\textcolor{red}{\ding{55}}}}

\usepackage{cuted}

\definecolor{cvprblue}{rgb}{0.21,0.49,0.74}
\usepackage[pagebackref,breaklinks,colorlinks,allcolors=cvprblue]{hyperref}

\def\confName{CVPR}
\def\confYear{2027}

\title{Mamba-TADL: Long-Term Temporal Audio Description Localization}

\author{Adrienne Deganutti \quad Simon Hadfield \quad Andrew Gilbert\\
University of Surrey, UK\\
\vspace{-0.65cm}
}

\begin{document}
\maketitle
\begin{abstract}
Audio description is the short narration a broadcaster inserts within a movie or TV program so that blind and visually impaired viewers can follow the story. It must convey important visual information without interrupting dialogue or other essential sounds. Determining when to insert a description is challenging, as the suitability of a dialogue gap depends not only on its duration but also on the visual events and narrative context extending through the program. We introduce \textbf{Mamba-TADL}, a multimodal framework that directly localizes AD intervals within full-length programs rather than short, preselected clips. Our approach combines audio, visual, and speech-gap features through \textit{CueAlign}, a cue-guided modulation mechanism that conditions audiovisual representations on dialogue structure. A multiscale bidirectional Mamba detector learns narrative dependencies across description intervals throughout the entire program in a single forward pass. To support this task, we introduce \textbf{BBC-AD}, a dataset containing 333 full-length television programs, spanning 251 hours and 25,559 professionally produced human AD labels. 


\end{abstract}    
\vspace{-0.5cm}

\section{Introduction}
\label{sec:intro}

Audio description (AD) provides blind and visually impaired audiences with verbal descriptions of visual information in movies and television. A useful description must be inserted when it does not obscure dialogue or important sound, while remaining close enough to the visual event it describes. This makes AD placement a temporal localization problem rather than a purely generative one: the system must determine both \emph{what} visual information to describe and \emph{when} to insert the description. Existing guidance~\cite{wcag21, ofcom_access_services} recommends describing actions, characters, scene changes, and on-screen text while avoiding information that is already conveyed by dialogue or sound.

Recent work has begun to formalize AD placement as predicting temporal intervals in an audiovisual program~\cite{han2023autoad2, sterner2026and}. These methods have established useful benchmarks and evaluation protocols, but most operate on short, pre-segmented clips or candidate gaps. Such formulations do not expose the central difficulty of broadcast AD: a description may depend on events that occurred several minutes earlier, and a suitable insertion point may only become apparent after considering dialogue, scene structure, and the surrounding narrative. In addition, a speech gap is only a necessary condition for insertion. Many gaps are too short, occur during a transition, or are unsuitable because the visual event has not yet been established.

\begin{figure}[t]
  \centering
  \includegraphics[width=\linewidth]{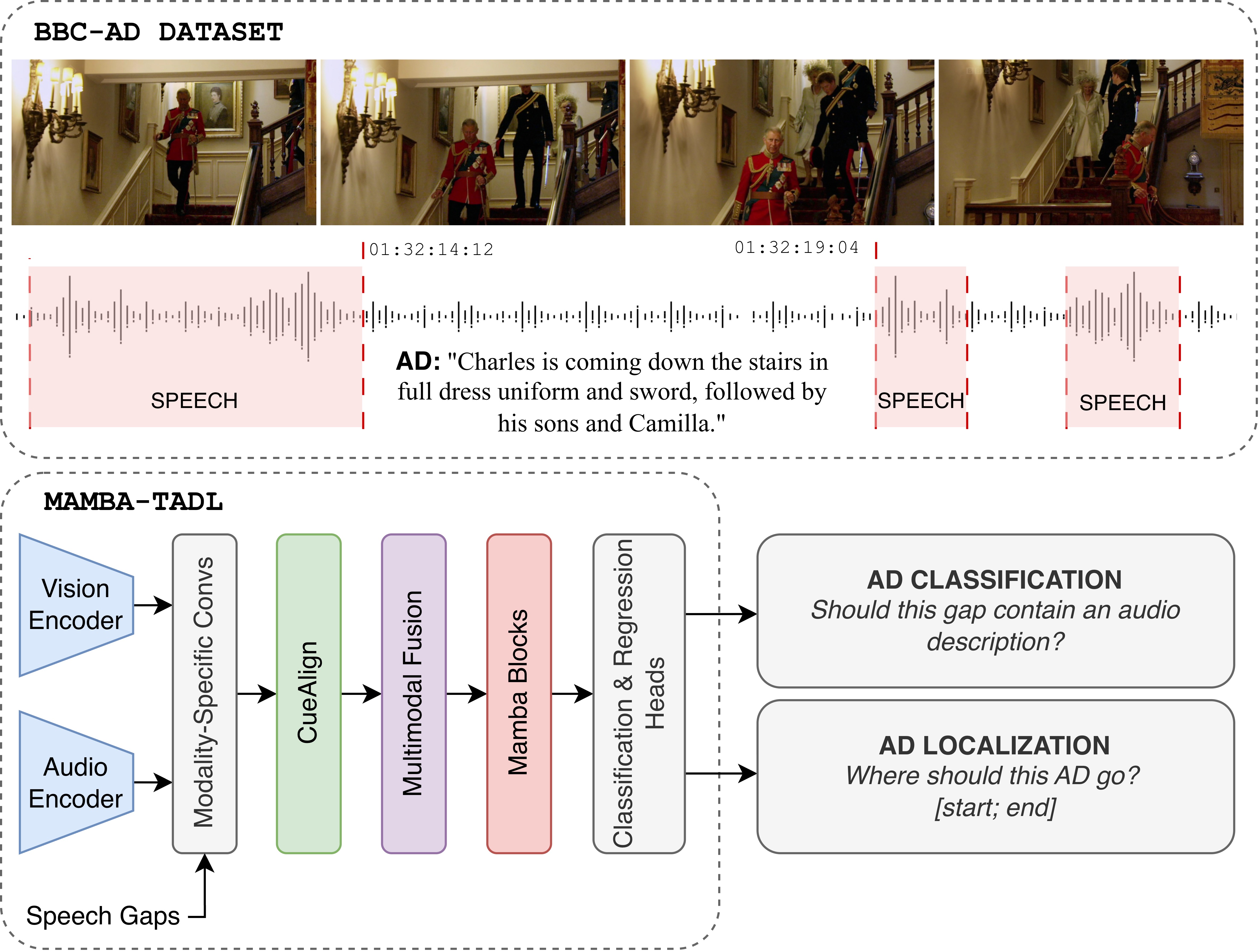}
  \caption{\textbf{Audio description localization in a full program.} We introduce \textbf{BBC-AD}, the first audio description dataset of full-length television programs. Our method, \textbf{Mamba-TADL}, combines audio, visual, and speech-gap features through \textit{CueAlign}, conditioning the audiovisual features on the dialogue structure, to temporally localize audio description locations across long real-world television programs. \vspace{-0.4cm}}
\label{fig:intro-teaser}
\end{figure}

We study long-term temporal AD localization directly from full-length programs. We take as input a program lasting 45 minutes on average, in which a number of brief pauses in dialogue coincide with visually informative events. Determining whether each pause is a suitable AD opportunity requires understanding the visual content, the surrounding audio context, and whether the pause provides sufficient space for narration, while also considering events elsewhere in the program. This makes localization fundamentally different from making independent decisions on short, pre-segmented clips. Moreover, these evidence sources are heterogeneous and can provide unequal training signals. In preliminary experiments, naive multimodal fusion learned strong shortcuts from individual streams, with the fused visual features providing a strong training signal while the speech-gap cue remained disproportionately predictive on held-out data. Thus, simply exposing a model to multiple modalities does not ensure that it learns complementary evidence. We introduce \textbf{CueAlign} to address this modality imbalance and encourage the fused streams to contribute complementary information.

We address these challenges with \textbf{Mamba-TADL}, a long-context detector for AD localization. The model predicts when an AD opportunity occurs and the temporal extent of the resulting narration interval. In a real-world system, these localization predictions determine which portion of the program should be described and the time available for the resulting narration. We therefore study AD localization as a problem in its own right, rather than addressing the generation of description content. Our model aligns all inputs on a shared temporal token grid and processes each modality with an appropriate stem. High-dimensional audio and visual embeddings are encoded by convolutional stems, while low-dimensional speech-gap signals use lightweight temporal cue branches. The resulting streams are fused before a multiscale temporal detection head.

To support research on this problem, we introduce \textbf{BBC-AD}, a dataset of full-length broadcast television programs annotated with AD intervals. The current dataset contains 333 programs and approximately 251 hours of video, with 25,559 AD labels. Unlike segment-level benchmarks, BBC-AD preserves the long temporal context of the original programs and therefore requires models to reason over dialogue, shots, and narrative events over extended durations.

Our contributions are the following:
\begin{itemize}
    \item We develop \textbf{Mamba-TADL}, which predicts the timing and duration of AD intervals over complete TV programs, overcoming the limited temporal context and redundant local decisions of clip-based detection methods.
    \item We propose \textbf{CueAlign} to address the modality imbalance of conventional multimodal fusion, where heterogeneous streams provide unequal training signals and encourage shortcut learning rather than complementary evidence.
    \item We introduce \textbf{BBC-AD}, a full-length broadcast dataset that enables temporal AD localization from the first to the last frame of real-world television programs, addressing the lack of long-form data for evaluating localization beyond pre-segmented clips.
\end{itemize}
\section{Related Works}
\label{sec:related_works}

\textbf{Audio Description Generation.} Existing AD generation methods~\cite{wang2021toward, ye2025focusedad, zhang2024mm, park2020identity, raajesh2024micap, khandelwal2025more, deganutti2025dante} assume that the temporal unit to be described is already given. AutoAD~\cite{han2023autoad}, DistinctAD~\cite{fang2025distinctad}, Movie-BLIP2 and Movie-Llama2~\cite{han2024autoad} input a fixed set of eight frames sampled from the corresponding AD segment, implicitly assuming that the visual content being described is temporally aligned with its placement. However, in practice, AD is often inserted after the described event has occurred. Instead, \cite{zhou2024streaming} generates descriptions at set decoding points. However, as these are not dynamically determined from the audio stream, they do not account for the dialogue gaps and speech boundaries that constrain when the AD can realistically be inserted.

\vspace{0.5mm}
\noindent \textbf{Audio Description Placement and Localization.} Recent works address the temporal placement of AD. AutoAD~II~\cite{han2023autoad2} uses a classification head to predict whether speech gaps of 2--5\,seconds should contain AD. Cue2Narrate~\cite{gupta2026visual} separates the visual-cue window from the narration window, recognizing that an AD may follow the visual event it describes. In~\cite{sterner2026and}, AD placement is formulated as a constrained global optimization problem that jointly considers visual salience and dialogue gaps when scheduling candidate descriptions. These approaches address key aspects of AD placement, but leave open whether placement can be learned directly from continuous audiovisual streams while maintaining long-term narrative context.

\vspace{0.5mm}
\noindent \textbf{Long-Context and Narrative-Aware Modeling.} Long-form AD requires modeling dependencies beyond individual scenes. Recent work has introduced longer temporal context into AD generation and placement. CA$^3$D~\cite{lee2025now} uses an S4-based temporal feature enhancement module to capture longer-term dependencies for AD event detection, while NarrAD~\cite{park2025narrad} incorporates movie-level narrative context for AD generation. More recently, StoryTeller~\cite{hahm2026storyteller} maintains an evolving narrative memory across scenes, and StrAD~\cite{spravil2026strad} considers AD generation over full-length videos in a streaming setting. Beyond AD, recent work has explored efficient long-context multimodal video understanding. VideoMamba~\cite{li2024videomamba} and EAV-Mamba~\cite{zhang2025eav} use state-space models to capture long-range audiovisual dependencies, while Vamba~\cite{ren2025vamba} and TimeViper~\cite{xu2026timeviper} extend this paradigm to hour-long multimodal sequences. LongVideoBench~\cite{wu2024longvideobench} demonstrates the need to reason across extended multimodal videos. These works motivate long-context modeling for AD placement, where visual, audio, and narrative context must be considered jointly.

\vspace{0.5mm}
\noindent \textbf{Multimodal Fusion.} Multimodal fusion ranges from feature concatenation to adaptive weighting and cross-modal conditioning. Chameleon~\cite{team2024chameleon} concatenates image and text tokens, while AdaMVS~\cite{dong2026moving} adaptively weights multiview inputs. Our gated fusion adapts the latter to multimodal streams. However, weighting assumes modalities are directly comparable, while conditioning lets one modality reshape another. FiLM~\cite{perez2018film} uses feature-wise scale and shift for conditioning, while Flamingo~\cite{alayrac2022flamingo} introduces gated cross-attention to gradually incorporate conditioning information. Closest to our approach, FocusAlign in BiScopeNet~\cite{rahmaniboldaji2026sub} aligns video and text through text-guided cross-attention with a gated residual, preventing premature reliance on the conditioning signal.

\section{Datasets}

\vspace{-0.1cm}
\subsection{BBC-AD}

\begin{figure}[t]
  \centering
  \includegraphics[width=0.85\linewidth]{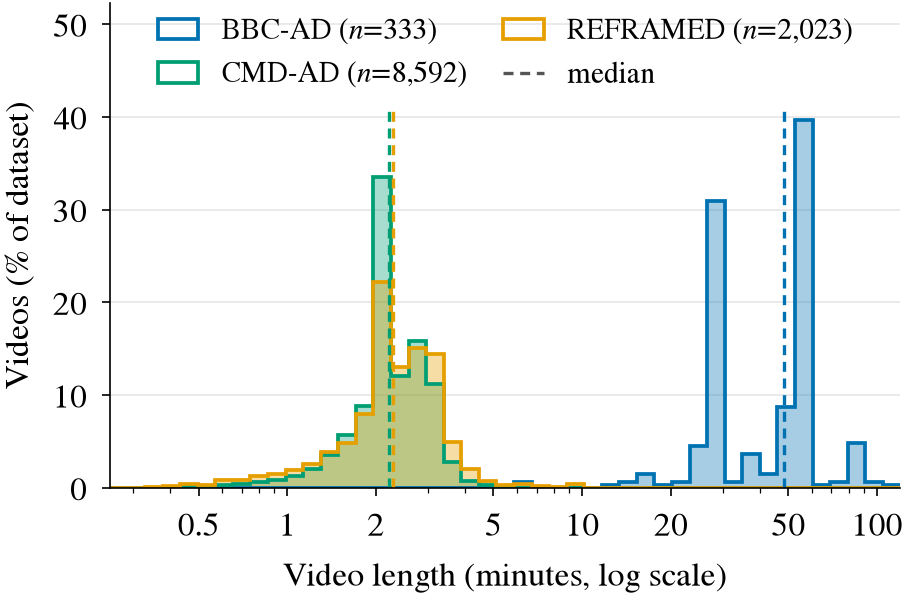}
  \caption{\textbf{Video length.} Density of video length on a log scale for each dataset. BBC-AD contains complete broadcasts (6--110\,min), whereas CMD-AD and REFRAMED are short clips around 2\,min. \vspace{-0.6cm}}
\label{fig:dataset}
\end{figure}

Existing AD datasets such as CMD-AD~\cite{han2024autoad} and REFRAMED~\cite{sterner2026reframed} are built from short, preselected movie excerpts, so a model trained on them never has to decide where to describe within a complete program. We introduce BBC-AD, a dataset of full-length broadcast television programs recorded in the wild and preserved at the full transmission length. BBC-AD is drawn from the BBC's broader audiovisual collection~\cite{bbcavs10k}. Each sample is one BBC program: the interlaced picture, the program soundtrack, a separate narration-only audio description stream and the broadcast subtitles, stored together in the transport stream. The dataset contains 333 programs that total 251.5 hours of video. \cref{tab:data} compares it with CMD-AD and REFRAMED and \cref{fig:dataset} shows the length distributions. To the best of our knowledge, this is the first AD localization dataset to process full-length television programs from the first decoded frame of the transport stream to the last. This introduces a different localization challenge: the model must reason over an ongoing program that the listener has already been following for tens of minutes, rather than over an isolated, pre-segmented clip. Due to copyright restrictions, we only release the AD localization labels, the speech intervals, and the pre-extracted audio and vision features used in our experiments at \textit{[link removed for anonymity]}.

\begin{table}[h]
\caption{\textbf{Dataset Statistics.} Comparison of dataset scale and audio description distribution across BBC-AD (ours), CMD-AD~\cite{han2024autoad}, and the ``US'' version of REFRAMED~\cite{sterner2026reframed}.}
\centering
\resizebox{\linewidth}{!}{%
\begin{tabular}{lrrr}
\toprule
 & Long-Form & \multicolumn{2}{c}{Segment-Level} \\
\cmidrule(lr){2-2} \cmidrule(lr){3-4}
 & \textbf{BBC-AD} & CMD-AD & REFRAMED \\
\midrule
Programs / Movies    & 333 & 1,426 & 206 \\
Segments               & 333 & 8,592 & 2,023 \\
Duration (hours)       & 251.5 & 328.6 & 81.2 \\
Avg. length (min)      & 45.3  & 2.3  & 2.4 \\
Min. length (min)      & 6.2   & 0.34 & 0.36 \\
Max. length (min)      & 109.9 & 5.0 & 10.0 \\
\midrule
AD labels              & 25,559 & 96,873 & 53,150 \\
AD per min             & 1.69 & 4.91 & 10.91 \\
Avg. AD length (sec)   & 4.43 & 2.83 & 1.93 \\
Runtime described (\%) & 12.5 & 23.2 & 35.1 \\
\bottomrule
\end{tabular}}
\label{tab:data}
\vspace{-0.1cm}
\end{table}

\vspace{0.5mm}
\noindent \textbf{Genre.}
BBC-AD is drawn from factual, drama, and comedy broadcasts recorded between 2007 and 2017. The set comprises 175 factual programs (126.7\,h), 103 dramas (97.8\,h) and 55 comedies (26.5\,h). Factual programs are mostly documentaries about nature, history, and food. Drama covers crime, period drama, science fiction, and soaps. Comedy is dominated by sitcoms. Description density differs sharply by genre and reflects editing conventions rather than a fixed rate: drama averages 2.36 descriptions per minute and 19.1\% of runtime described, against 1.46 / 8.6\% for comedy and 1.23 / 7.9\% for factual. Subtitled speech likewise occupies more of comedy (79.7\%) and factual (78.1\%) than drama (60.5\%), so the gaps available for narration depend on genre. A model that only sees one genre would learn a misleading prior on how long and how often to describe.


\vspace{0.5mm}
\noindent \textbf{Annotations.}
Every description in BBC-AD was written and voiced for broadcast, so the labels reflect real placement decisions by professionals, rather than crowd-sourced estimates. A description interval is defined by the duration of its narration in the AD stream. We recover these intervals automatically from the narration audio by detecting voiced segments and matching them to the corresponding script lines, after correcting for a per-program audiovisual alignment offset. Detected start times agree with lag-corrected script times within 0.5\,s for 84.3\% of descriptions (median absolute difference 0.07\,s), while detected end times occur a median 0.75\,s earlier, reflecting script intervals that extend beyond the actual voiced narration.

\begin{table}[h]
\caption{\textbf{Speech gaps and AD in BBC-AD.} Gaps are the intervals between consecutive subtitled speech intervals. A gap is counted as described if an AD overlaps it by at least 0.5\,s.}
\centering
\resizebox{\linewidth}{!}{%
\begin{tabular}{lrrrrrr}
\toprule
Gap length (s) & $<$1 & 1--2 & 2--5 & 5--10 & 10--30 & $\geq$30 \\
\midrule
Gaps          & 1,181 & 15,146 & 17,505 & 7,286 & 4,645 & 999 \\
With AD (\%)  & 4.2   & 7.8    & 29.2   & 69.1  & 83.4  & 99.6 \\
\bottomrule
\end{tabular}}
\label{tab:gaps}
\vspace{-0.1cm}
\end{table}

\begin{figure*}[t]
  \centering
  \includegraphics[width=\linewidth]{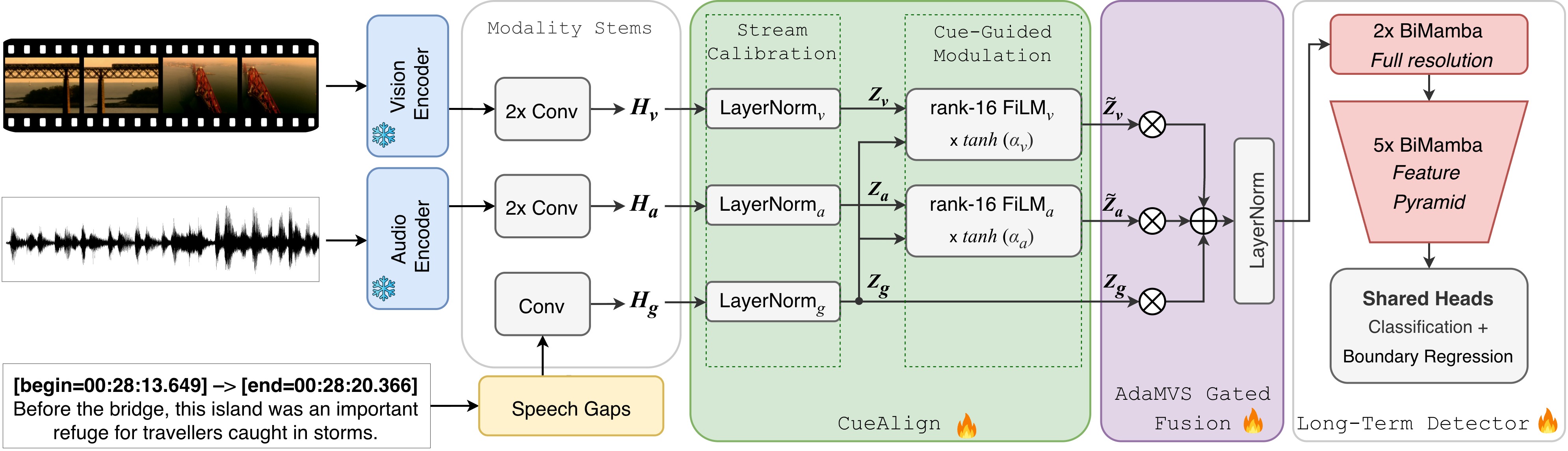}
    \caption{\textbf{Overview of Mamba-TADL.} Audio, vision and the speech-gap signal are placed on a shared token grid and encoded by modality-specific stems. CueAlign normalizes each stream and modulates the audio and visual streams with a per-token scale and shift predicted from the gap stream through a rank-16 map. A gate initialized at zero controls the modulation of each content stream. Gated fusion weights the three streams, and a bidirectional Mamba pyramid with shared heads predicts AD intervals over the whole program in one forward pass.}
\label{fig:overview}
\vspace{-0.3cm}
\end{figure*}

\vspace{0.5mm}
\noindent \textbf{Dialogue.}
The broadcast subtitles provide the dialogue intervals used to derive the speech-gap cue (\cref{subsec:inputs_modalities}). Once the program is aligned to the voice activity, subtitled speech covers 73.7\% of the total runtime. \cref{tab:gaps} demonstrates why AD localization cannot be reduced to identifying available speech gaps. Only 29.2\% of 2--5\,s gaps contain a description, and roughly one third of 5--10\,s gaps remain undescribed. Thus, a pause does not imply that AD should occur there. Selecting an AD location depends on additional evidence from the surrounding content.

\section{Methodology}

\cref{fig:overview} shows an overview of Mamba-TADL. Audio, vision, and speech-gap inputs are temporally aligned and encoded by modality-specific stems (\cref{subsec:inputs_modalities}). CueAlign conditions the audio and visual streams on the speech-gap cue before gated fusion (\cref{subsec:cue_align,subsec:fusion-method}). A long-term bidirectional Mamba detector then predicts AD intervals over the full program (\cref{subsec:mamba-method}).

\smallskip
\noindent \textbf{Problem Formulation.} A program is a video of duration $D$ with its soundtrack. Its audio description is a set of non-overlapping intervals $\mathcal{Y}=\{(s_j,e_j)\}_{j=1}^{N}$ in which a narrator speaks a single description. The AD localization task predicts $\hat{\mathcal{Y}}$ given the program video, soundtrack, and subtitles, without access to the AD narration track. We treat the task as single-class temporal localization with two extra properties: predicted descriptions must not overlap, and decisions require long-range context. A model must therefore read the whole program ($\sim$11k tokens per hour).

\subsection{Inputs and Modality Stems}\label{subsec:inputs_modalities}

All input modalities are aligned on a common temporal grid, using 16-frame windows sampled at a stride of 8 frames. Audio is aligned to the first decoded video frame using the transport stream timestamps. Ground-truth AD boundaries at time $t$ therefore map to grid position $(tf-8)/8$ across all modalities. We extract each modality at its native temporal resolution and average it within each grid window. At $f=25$\,fps, each token therefore represents a 0.64\,s window, with a 0.32\,s overlap between consecutive tokens. A program of $T$ tokens is described by three aligned sequences, defined below.

\vspace{0.5mm}
\noindent \textbf{Audio.} The program soundtrack is decoded to mono 16\,kHz audio and encoded with a pretrained audio encoder. Its frame-level representations are temporally pooled within each token interval, yielding $\mathbf{A}\in\mathbb{R}^{T\times d_a}$.

\vspace{0.5mm}
\noindent \textbf{Vision.} The center frame of each token is deinterlaced, resized to $224\times224$, and encoded with a pretrained vision encoder. We use the resulting frame-level representation as each token's visual feature, yielding $\mathbf{V}\in\mathbb{R}^{T\times d_v}$. We use frame-level features rather than a temporally aggregated representation, leaving temporal modeling to the subsequent Mamba backbone.

\vspace{0.5mm}
\noindent \textbf{Speech Gaps.} We derive a binary speech-gap signal from the program's dialogue intervals. Intervals corresponding to non-dialogue content, such as sound labels or song lyrics, are excluded, and the remaining intervals are temporally aligned with the program audio. For each token, we set the gap signal to one when its center falls outside all dialogue intervals, and zero otherwise.

\vspace{0.5mm}
\noindent \textbf{Stems.} $\mathbf{A}$ and $\mathbf{V}$ are standardized per channel using training-set statistics. Each is then projected to $d=512$ channels by its own stem of two 1D convolutions with kernel size 3, each followed by a ReLU, giving $\mathbf{H}_a,\mathbf{H}_v\in\mathbb{R}^{T\times d}$. The binary gap signal instead passes through a lightweight cue branch: a 1D convolution with kernel size 31 (a context of $\pm$15 tokens, $\approx$9.9\,s in total), a ReLU and a linear projection to $d$ channels, giving $\mathbf{H}_g\in\mathbb{R}^{T\times d}$. The wide kernel gives every token a summary of the dialogue structure around it, such as the extent of the gap it falls in and the proximity of nearby dialogue.

\subsection{CueAlign} \label{subsec:cue_align}
The speech-gap signal is a localization cue: the same visual or audio event may be a valid AD opportunity or not depending on its position relative to dialogue. A visual change during dialogue is typically unavailable for narration, whereas the same change at the start of a long gap may be suitable. Treating the gap as a third fusion input leaves the audio and visual features unchanged, requiring the detector to learn this dependence from independent streams. CueAlign instead conditions the content streams on dialogue structure before fusion. This introduces two challenges: the three stem outputs differ substantially in scale, while the binary cue provides limited information for dense feature modulation. CueAlign therefore calibrates the streams, applies low-rank cue-guided modulation to the audio and visual features, and uses zero-initialized per-stream gates to control its strength. The gap stream remains unmodulated and is retained as an explicit fusion input.

\vspace{0.5mm}
\noindent \textbf{Stream calibration.} Each stream is normalized per token by its own LayerNorm, $\mathbf{Z}_m=\mathrm{LN}_m(\mathbf{H}_m)$ for $m\in\{a,v,g\}$, with a separate learnable gain and bias. Calibration removes scale differences inherited from the stems, ensuring that the modulation in~\cref{eq:modulation} has comparable magnitude across audio and visual streams. This also prevents differences in feature magnitude from determining the conditioning's relative strength.

\vspace{0.5mm}
\noindent \textbf{Cue-guided modulation.} The calibrated gap stream predicts a per-token scale $\boldsymbol{\Gamma}_m$ and shift $\mathbf{B}_m$ for each content stream through a rank-$r{=}16$ map (two $1{\times}1$ convolutions), and applies them as gated feature-wise linear modulation~\cite{perez2018film}:
\begin{equation}
    \tilde{\mathbf{Z}}_m
      = \mathbf{Z}_m\odot(1+\gamma_m\boldsymbol{\Gamma}_m)
        + \gamma_m\mathbf{B}_m,
    \qquad m\in\{a,v\},
    \label{eq:modulation}
\end{equation}
with $\gamma_m=\tanh(\alpha_m)$ and $\alpha_m$ initialized at $0$ as in Flamingo~\cite{alayrac2022flamingo}, so CueAlign starts as calibration alone. The gap stream is left unchanged. The low-rank bottleneck limits the capacity of the cue-to-feature mapping, reducing the number of interactions learned from the binary cue. Because $\mathbf{Z}_g$ comes from the 31-token cue branch, the modulation at token $t$ depends on the dialogue within a local $\approx$10\,s temporal context, rather than on whether $t$ itself is in a gap.

\subsection{Gated Stream Fusion} \label{subsec:fusion-method}

We combine the three CueAlign outputs using gated fusion adapted from AdaMVS~\cite{dong2026moving}, treating the modalities as views. Each stream is projected by its own $1\times1$ convolution and scored by a modality-specific MLP with hidden widths $d$, $d/2$, and $d/4$. During training, the scores are averaged over the tokens in each training window, and Gumbel-Softmax~\cite{jang2017categorical} samples a shared modality weight for the window. At inference, we compute weights independently for each token using noise-free softmax with $\tau=0.95$. The fused representation is then:
\begin{equation}
    \mathbf{f}_t=\mathrm{LN}(\sum_{m\in\{a,v,g\}} w_{m,t}\,\mathbf{x}_{m,t})
\end{equation}
where $\mathbf{x}_{m,t}$ is the $t$-th token of the projected stream. Calibration ensures these weights operate on streams with comparable feature magnitudes, rather than letting encoder scale determine their relative contribution.

\subsection{Long-Term Bidirectional Mamba Detector} \label{subsec:mamba-method}

We build on ActionFormer~\cite{zhang2022actionformer} by using the bidirectional Mamba backbone of ActionMamba~\cite{chen2026video} and adapting its training and decoding to full-length programs.

\vspace{0.5mm}
\noindent\textbf{Backbone.}
The fused sequence $\mathbf{F}\in\mathbb{R}^{T\times d}$ is processed by two full-resolution blocks followed by five downsampling blocks. Each block applies a residual bidirectional Mamba~\cite{gu2023mamba} layer: after LayerNorm, the sequence is scanned forward and backward by selective state-space layers and their outputs are added. The result is then combined with the block input through DropPath. Running the scan in both temporal directions lets each output draw on earlier and later points in the program, while the cost remains linear in sequence length. Each downsampling block is followed by max pooling with stride 2. The output of the full-resolution blocks and the five downsampling outputs form a six-level feature pyramid with strides of $1,2,\ldots,32$ tokens, corresponding to temporal resolutions of 0.32--10.24\,s.

\vspace{0.5mm}
\noindent \textbf{Interval prediction and training targets.}
At each pyramid location $i$ at level $l$, shared heads predict a classification probability $p_i$ and start/end distances $(\hat d_i^s,\hat d_i^e)$, with distances expressed in units of the level stride $\sigma_l$ and scaled by a learnable per-level factor. Each head uses three 1D convolutions (kernel size 3), with LayerNorm and ReLU between layers. Following center sampling~\cite{tian2019fcos}, a location is assigned to description $j$ if it lies within the description and within $1.5\sigma_l$ of its center, with the larger boundary distance determining the pyramid level via ranges $[0,4],[4,8], \ldots,[64,\infty)$ tokens. Locations matching multiple descriptions are assigned to the shortest. The loss combines focal classification and distance-IoU regression losses, normalized by an exponential moving average of positive locations as in \cite{zhang2022actionformer}.

\vspace{0.5mm}
\noindent \textbf{Program-level training and inference.}
Complete programs contain up to 20.6k tokens (110\,min), making full-sequence training impractical. We therefore train on temporal windows of $L$ tokens. Each program is divided into $\lceil T/L\rceil$ consecutive, non-overlapping windows, which are shuffled across programs each epoch. A description is assigned to a window when at least half of its duration falls within it, and is clipped to the window boundaries.

At inference, the full program is processed in a single forward pass. Stride-2 pooling produces $\lceil T/2^l\rceil$ tokens at level $l$, requiring neither padding nor masking. We use neither sliding windows nor post-hoc stitching, allowing the bidirectional state-space backbone to exploit full context without boundary effects. Thus, $L$ controls training context and the number of training windows, but not the inference context. We decode intervals from the 2,000 highest-scoring locations at each level and apply non-maximum suppression. We use $L=1024$ tokens (5.5\,min at $f=25$\,fps).
\begin{table*}[t]
    \caption{\textbf{Main results.} Results on the test splits of (a)~\textbf{BBC-AD}, (b)~\textbf{CMD-AD}, and (c)~\textbf{REFRAMED}.
    A: audio, V: video, G: speech gaps. avg is the mean over tIoU 0.1--0.5. Gap id.: gap identification on ROC-AUC of 2--5\,s gaps. The Baseline places one description in every speech gap of at least $k$\,s. $^\ast$Re-implemented method. The text is discarded, and only the timing is scored. Mamba-TADL rows without G use stream calibration only. Single-input rows have no CueAlign or fusion. \textbf{Bold} numbers denote the best performance, and \underline{underlined} numbers denote the second best. \vspace{-0.3cm}}
    \label{tab:main_results}
    \centering
    \footnotesize
    \begin{subtable}{\linewidth}
        \centering
        \caption{BBC-AD}
        \label{tab:main}
        \resizebox{\linewidth}{!}{%
        \begin{tabular}{llcccccccc}
        \toprule
         & & \multicolumn{3}{c}{mAP} & \multicolumn{3}{c}{F1} & Gap id. \\
        \cmidrule(lr){3-5}\cmidrule(lr){6-8}\cmidrule(lr){9-9}
        Method & Input & @0.3 & @0.5 & avg & @0.3 & @0.5 & avg & ROC-AUC \\
        \midrule
        Baseline $(k=1\,s)$ & G & 15.86 & 3.65 & 16.46 & 29.53 & 14.41 & 28.30 & 72.29 \\
        \midrule
        ActionFormer~\cite{zhang2022actionformer} & V+A & \underline{46.9}{\scriptsize$\pm$0.7} & 22.5{\scriptsize$\pm$0.9} & \underline{44.1}{\scriptsize$\pm$0.5} & \underline{50.4}{\scriptsize$\pm$0.5} & 31.8{\scriptsize$\pm$1.1} & \underline{48.1}{\scriptsize$\pm$0.5} & 72.2{\scriptsize$\pm$1.0} \\
        AutoAD~II~\cite{han2023autoad2} \scriptsize(TFM) $^\ast$ & V+G & 21.2{\scriptsize$\pm$0.0} & 4.8{\scriptsize$\pm$0.0} & 21.7{\scriptsize$\pm$0.0} & 37.3{\scriptsize$\pm$0.2} & 18.0{\scriptsize$\pm$0.3} & 35.9{\scriptsize$\pm$0.2} & 72.1{\scriptsize$\pm$0.6} \\
        AutoAD~II~\cite{han2023autoad2} \scriptsize(BERT) $^\ast$ & V+A+G & 21.1{\scriptsize$\pm$0.1} & 4.8{\scriptsize$\pm$0.0} & 21.6{\scriptsize$\pm$0.1} & 37.6{\scriptsize$\pm$0.4} & 18.0{\scriptsize$\pm$0.2} & 35.9{\scriptsize$\pm$0.3} & 70.9{\scriptsize$\pm$1.1} \\
        CA$^{3}$D~\cite{lee2025now} $^\ast$ & V & 15.3{\scriptsize$\pm$0.7} & 5.3{\scriptsize$\pm$0.3} & 15.2{\scriptsize$\pm$0.5} & 24.8{\scriptsize$\pm$0.8} & 14.6{\scriptsize$\pm$0.7} & 23.8{\scriptsize$\pm$0.9} & 56.0{\scriptsize$\pm$0.8} \\
        CA$^{3}$D~\cite{lee2025now} $^\ast$ & V+A & 25.8{\scriptsize$\pm$0.8} & 11.6{\scriptsize$\pm$0.7} & 24.9{\scriptsize$\pm$0.7} & 34.4{\scriptsize$\pm$1.2} & 23.4{\scriptsize$\pm$1.2} & 33.2{\scriptsize$\pm$1.1} & 62.8{\scriptsize$\pm$3.6} \\
        \midrule
        Mamba-TADL (ours) & A & 42.9{\scriptsize$\pm$1.1} & 23.8{\scriptsize$\pm$0.7} & 41.1{\scriptsize$\pm$0.9} & 48.4{\scriptsize$\pm$1.7} & 33.5{\scriptsize$\pm$0.8} & 46.9{\scriptsize$\pm$1.3} & 73.6{\scriptsize$\pm$0.7} \\
        Mamba-TADL (ours) & V+A & 44.7{\scriptsize$\pm$0.5} & \underline{24.4}{\scriptsize$\pm$0.5} & 42.7{\scriptsize$\pm$0.5} & 49.4{\scriptsize$\pm$1.0} & \underline{34.3}{\scriptsize$\pm$0.2} & 47.9{\scriptsize$\pm$0.8} & \underline{74.7}{\scriptsize$\pm$1.1} \\
        Mamba-TADL (ours) & V+A+G & \textbf{48.2}{\scriptsize$\pm$1.1} & \textbf{25.9}{\scriptsize$\pm$1.1} & \textbf{45.9}{\scriptsize$\pm$0.8} & \textbf{53.3}{\scriptsize$\pm$1.1} & \textbf{35.9}{\scriptsize$\pm$0.6} & \textbf{51.2}{\scriptsize$\pm$0.9} & \textbf{77.2}{\scriptsize$\pm$1.2} \\
        \bottomrule
        \end{tabular}}
    \end{subtable}

    \vspace{0.7em}

    \begin{subtable}[t]{0.48\linewidth}
        \centering
        \caption{CMD-AD}
        \label{tab:cmd-results}
        \setlength{\tabcolsep}{3pt}
        \begin{tabular}{llcccc}
        \toprule
        & & \multicolumn{3}{c}{mAP} & \\
        \cmidrule(lr){3-5}
        Method & Input & @0.3 & @0.5 & avg & F1 avg \\
        \midrule
        Baseline & G & 7.54 & 3.47 & 7.85 & 21.06 \\
        \midrule
        ActionFormer & V+A & \textbf{61.4}{\scriptsize$\pm$0.3} & \textbf{41.9}{\scriptsize$\pm$0.3} & \textbf{58.5}{\scriptsize$\pm$0.2} & \textbf{61.2}{\scriptsize$\pm$0.2} \\
        AutoAD~II \scriptsize(TFM) & V+G & 14.2{\scriptsize$\pm$0.0} & 6.4{\scriptsize$\pm$0.0} & 14.5{\scriptsize$\pm$0.0} & 32.9{\scriptsize$\pm$0.0} \\
        AutoAD~II \scriptsize(BERT) & V+A+G & 14.2{\scriptsize$\pm$0.0} & 6.4{\scriptsize$\pm$0.0} & 14.5{\scriptsize$\pm$0.0} & 33.0{\scriptsize$\pm$0.0} \\
        CA$^{3}$D & V & 25.3{\scriptsize$\pm$3.9} & 6.3{\scriptsize$\pm$6.4} & 25.6{\scriptsize$\pm$1.4} & 34.6{\scriptsize$\pm$1.1} \\
        CA$^{3}$D & V+A & 42.7{\scriptsize$\pm$2.7} & 17.7{\scriptsize$\pm$4.0} & 37.0{\scriptsize$\pm$1.9} & 45.1{\scriptsize$\pm$1.4} \\
        \midrule
        Mamba-TADL & V+A+G & \underline{54.7}{\scriptsize$\pm$0.6} & \underline{39.4}{\scriptsize$\pm$0.6} & \underline{52.6}{\scriptsize$\pm$0.4} & \underline{53.3}{\scriptsize$\pm$0.6} \\
        \bottomrule
        \end{tabular}
    \end{subtable}
    \hfill
    \begin{subtable}[t]{0.48\linewidth}
        \centering
        \caption{REFRAMED}
        \label{tab:reframed-results}
        \setlength{\tabcolsep}{3pt}
        \begin{tabular}{llcccc}
        \toprule
         & & \multicolumn{3}{c}{mAP} & \\
        \cmidrule(lr){3-5}
        Method & Input & @0.3 & @0.5 & avg & F1 avg \\
        \midrule
        Baseline & G & 8.02 & 2.86 & 8.03 & 21.94 \\
        \midrule
        ActionFormer & V+A & \textbf{66.2}{\scriptsize$\pm$0.5} & \textbf{36.2}{\scriptsize$\pm$0.3} & \textbf{61.1}{\scriptsize$\pm$0.6} & \textbf{61.6}{\scriptsize$\pm$0.6} \\
        AutoAD~II \scriptsize(TFM) & V+G & 7.4{\scriptsize$\pm$0.0} & 2.2{\scriptsize$\pm$0.0} & 7.4{\scriptsize$\pm$0.0} & 19.5{\scriptsize$\pm$0.0} \\
        AutoAD~II \scriptsize(BERT) & V+A+G & 7.5{\scriptsize$\pm$0.1} & 2.3{\scriptsize$\pm$0.0} & 7.5{\scriptsize$\pm$0.0} & 19.5{\scriptsize$\pm$0.0} \\
        CA$^{3}$D & V & 40.0{\scriptsize$\pm$0.8} & 18.3{\scriptsize$\pm$1.1} & 36.8{\scriptsize$\pm$0.7} & 48.9{\scriptsize$\pm$1.3} \\
        CA$^{3}$D & V+A & 50.1{\scriptsize$\pm$2.0} & 25.7{\scriptsize$\pm$1.1} & 46.0{\scriptsize$\pm$1.6} & 54.8{\scriptsize$\pm$2.3}\\
        \midrule
        Mamba-TADL & V+A+G & \underline{62.7}{\scriptsize$\pm$1.7} & \underline{32.4}{\scriptsize$\pm$1.2} & \underline{57.4}{\scriptsize$\pm$1.4} & \underline{59.1}{\scriptsize$\pm$1.2} \\
        \bottomrule
        \end{tabular}
    \end{subtable}
\end{table*}

\section{Experiments}

We evaluate our three contributions: (i)~BBC-AD comparison with AD placement methods and temporal detectors on full-program and segment-level datasets (\cref{subsec:dataset-results}), (ii)~Long-term detection: ablation of training-window duration and inference context (\cref{subsec:mamba_duration}), and (iii)~CueAlign: component and modality ablations (\cref{subsec:cue-align-results}).

\vspace{0.5mm}
\noindent\textbf{Evaluation Metrics.}
We evaluate single-class temporal detection on each test split, reporting interpolated AP at tIoU thresholds $\{0.1,0.2,0.3,0.4,0.5\}$ and their mean (avg mAP), together with precision, recall, and F1. For gap-level evaluation, a gap is positive if ground truth covers at least 1\,s, and is scored by the highest-scoring prediction overlapping it by at least 0.5\,s. We report ROC-AUC over 2--5\,s gaps, following~\cite{han2023autoad2}.

\vspace{0.5mm}
\noindent \textbf{Implementation Details.} BBC-AD is split into 283 training, 30 validation, and 20 test programs. Audio is encoded with pretrained BEATs~\cite{beats}, and vision with DINOv3 ViT-L/16~\cite{oriane2026dinov3}. Both encoders are frozen during training. All models use $d=512$. Each Mamba layer has state size 16, convolution width 4, and expansion factor 1, with DropPath rate 0.1. We train with AdamW (learning rate $3\times10^{-4}$, weight decay 0.05) on one 1024-token window per step, using a 5-epoch linear warm-up followed by cosine decay over 60 epochs, and clip gradients to 1.0. The focal loss uses $\alpha=0.25$ and $\gamma=2$, the classification bias is initialized to 0.01, and $N^+$ is an exponential moving average with momentum 0.9. Results are reported as mean $\pm$ standard deviation over 5 seeds, using the checkpoint with the best validation average mAP. Each model is trained on a single GeForce RTX 4090 GPU.

\vspace{0.5mm}
\noindent \textbf{Baselines.} We re-implement the two AutoAD~II~\cite{han2023autoad2} architectures (visual TFM and BERT-based multimodal classifier), as code is unavailable. We also re-implement CA$^3$D~\cite{lee2025now} and train ActionFormer~\cite{zhang2022actionformer} on our DINOv3 and BEATs features. Further implementation details are provided in the Appendix.

\subsection{Dataset Results} \label{subsec:dataset-results}

\cref{tab:main_results} compares Mamba-TADL with prior AD localization methods and temporal action detectors on BBC-AD, CMD-AD, and REFRAMED. On BBC-AD (\cref{tab:main}), gap identification achieves high scores because longer gaps are more likely to contain AD, yet F1 and mAP remain low. This shows that AD localization is more complex than simply identifying suitable gaps: the challenge is precisely localizing descriptions within them.

Among the detectors, \cref{tab:main} shows that the full Mamba-TADL model achieves the highest scores across all metrics. Its larger improvement at the relaxed threshold suggests that CueAlign primarily improves candidate-region selection, while precise temporal boundaries remain a regression problem. This effect is most evident where duration is least informative: for 2--5\,s gaps, CueAlign increases ROC-AUC from 74.7 to 77.2, demonstrating that it provides information beyond the duration prior. The impact of CueAlign is further explored in \cref{subsec:cue-align-results}.

On the segment-level datasets in \cref{tab:cmd-results,tab:reframed-results}, ActionFormer achieves the best performance across all metrics, with Mamba-TADL ranking second. These datasets contain frequent, short descriptions and therefore provide limited scope for the long-term temporal modeling that motivates Mamba-TADL. This setting is more closely matched to ActionFormer's local temporal inductive bias, which may explain its stronger performance. We further isolate the contribution of long-term modeling of Mamba-TADL in \cref{subsec:mamba_duration}.

\subsection{Long-Term Detection} \label{subsec:mamba_duration}

Mamba-TADL is trained on windows of $L$ tokens but processes complete programs at inference (\cref{subsec:mamba-method}). \cref{tab:seqlen} varies $L$ from 1\,min to the complete program and evaluates both full-program and windowed inference. ActionFormer is trained identically, with windows below 512 tokens padded for local attention.

\begin{table}[h]
    \caption{\textbf{Temporal context} on BBC-AD test. ActionFormer and Mamba-TADL (all three inputs, CueAlign and gated fusion) are trained on windows of $L$ tokens, with all other settings as in \cref{tab:main}. The column min gives the window duration at 25\,fps. Full: each test program is processed in a single forward pass. Windowed: it is split into non-overlapping windows of $L$ tokens that are processed independently. Last row: change from $L=1024$, the setting of \cref{tab:main}, to full programs.}
    \centering
    \resizebox{\linewidth}{!}{%
    \begin{tabular}{rrcccc}
    \toprule
    \multicolumn{2}{c}{Window} & \multicolumn{2}{c}{ActionFormer} & \multicolumn{2}{c}{Mamba-TADL} \\
    \cmidrule(lr){1-2}\cmidrule(lr){3-4}\cmidrule(lr){5-6}
    & & Windowed & \multicolumn{1}{c}{Full} & Windowed & \multicolumn{1}{c}{Full} \\
    \cmidrule(lr){3-3}\cmidrule(lr){4-4}\cmidrule(lr){5-5}\cmidrule(lr){6-6}
    $L$ & min & mAP avg & mAP avg & mAP avg & mAP avg \\
    \midrule
    192  & 1.0  & \textbf{43.8} & \textbf{45.2} & 41.9 & 41.8 \\
    384  & 2.0  & \textbf{44.7} & \textbf{45.3} & 43.7 & 44.1 \\
    1024 & 5.5  & 43.9 & 44.1 & \textbf{45.4} & \textbf{45.9} \\
    2048 & 10.9 & 43.3 & 43.5 & \textbf{44.4} & \textbf{44.5} \\
    4096 & 21.8 & 40.9 & 41.0 & \textbf{44.2} & \textbf{44.4} \\
    full & all  & 37.2 & 37.2 & \textbf{43.4} & \textbf{43.4} \\
    \midrule
    \multicolumn{2}{r}{1024 $\rightarrow$ full} & $-$6.7 & $-$6.9 & \textbf{$-$2.0} & \textbf{$-$2.5} \\
    \bottomrule
    \end{tabular}}
    \label{tab:seqlen}
\end{table}

\begin{figure}[h]
    \centering
    \includegraphics[width=\linewidth]{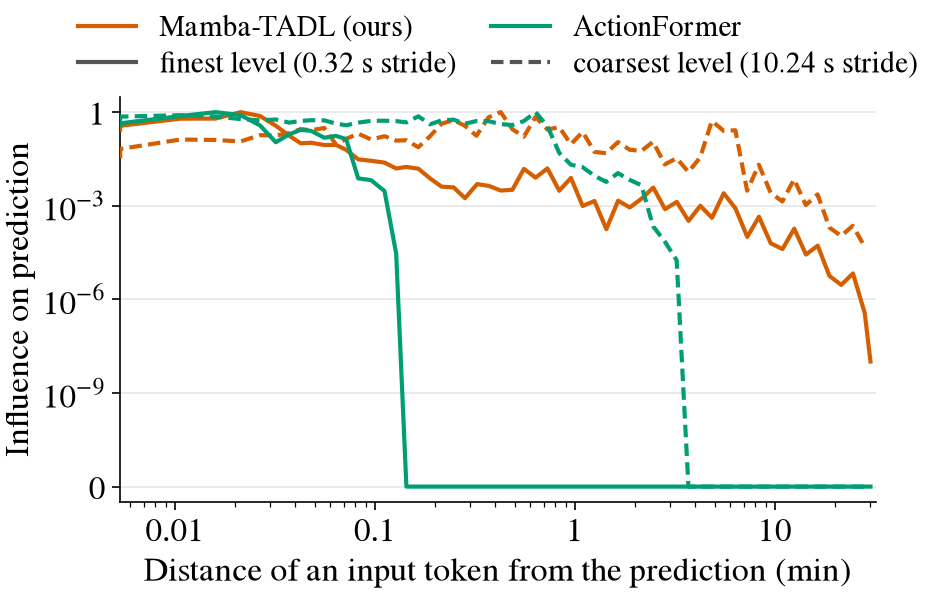}
    \caption{\textbf{Receptive fields of the trained detectors.} Influence of each input token on the classification score of the prediction at the middle of a 58\,min BBC-AD test program, on the finest and coarsest pyramid levels, for the $L=1024$ models of \cref{tab:main}.}
    \label{fig:receptive_field}
\end{figure}

The two models respond very differently to increasing context. From $L=1024$ to complete programs, ActionFormer loses 6.9 average mAP, compared with only 2.5 for Mamba-TADL, widening Mamba-TADL's margin from 1.8 to 6.2 points. ActionFormer is strongest at $L=384$, where its bounded local context is sufficient and Mamba-TADL has little long-range context to exploit. Notably, giving Mamba-TADL full-program context at test time changes average mAP by at most 0.5 at any $L$. \cref{fig:receptive_field} confirms this distinction. ActionFormer's influence is exactly zero beyond $\pm7$\,s at the finest level and $\pm3.5$\,min at the coarsest, whereas every token in the program influences every Mamba-TADL prediction. The influence decays with distance, but even at a distance of 5\,min it remains $\sim10^{-3}$ of the peak at the finest level and half of it at the coarsest. Together, these results prove Mamba-TADL's long-term modeling capability. We additionally report the low computational cost of program-level context in the Appendix, illustrating the practical advantage of linear-time sequence modeling for long-term AD localization.

\begin{figure*}[t]
  \centering
  \includegraphics[width=0.9\linewidth]{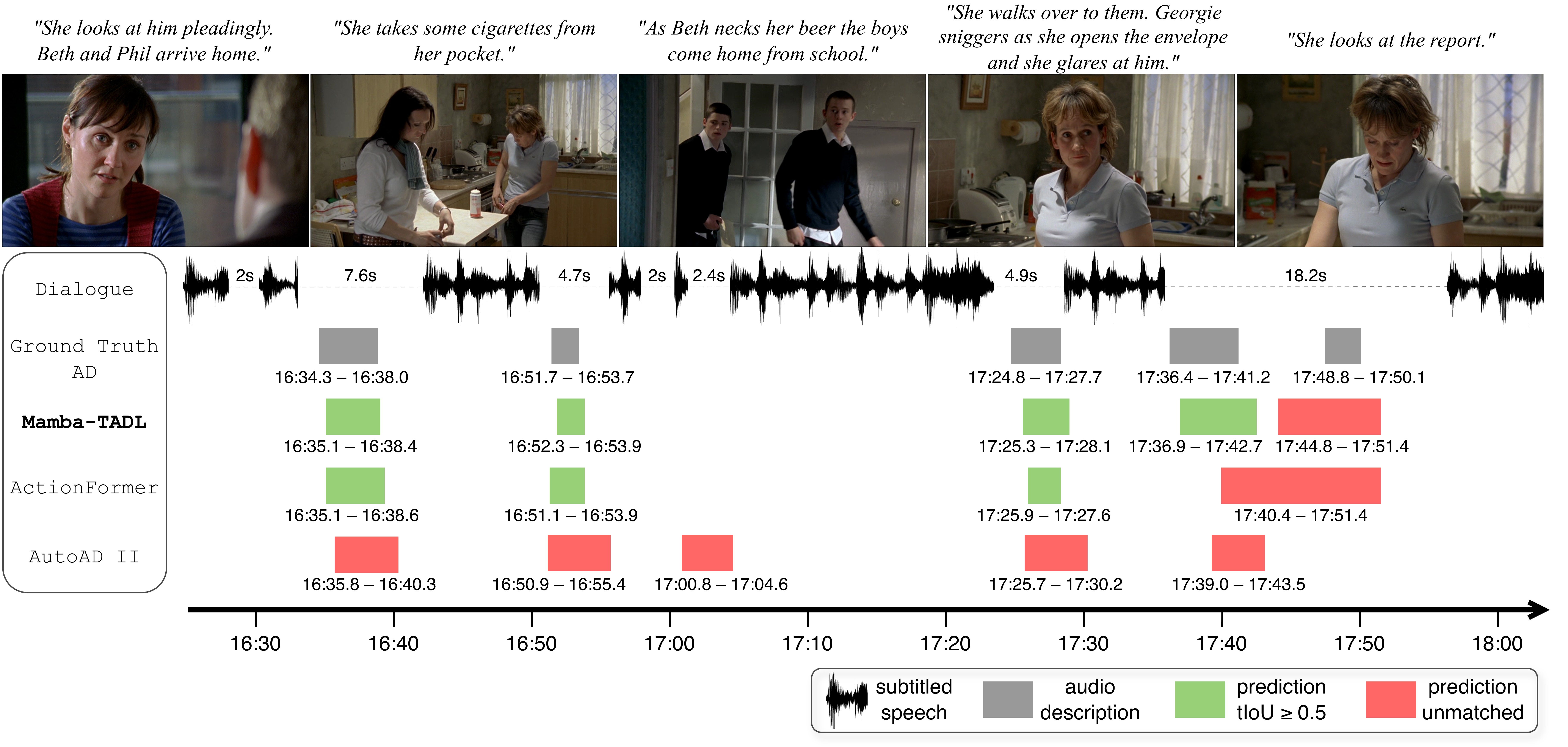}
  \vspace{-0.3cm}
    \caption{\textbf{Qualitative results.} 90 seconds of a BBC-AD test drama, showing description moments, subtitled speech, voiced descriptions, and predictions from each method above the F1 validation threshold. Green predictions match a description at tIoU $\geq 0.5$; red do not. Thus, highlighting Mamba-TADL's precise AD localization capabilities. \vspace{-0.5cm}}
\label{fig:qualitative}
\end{figure*}

\subsection{CueAlign Results} \label{subsec:cue-align-results}

\begin{table}[h]
\caption{\textbf{CueAlign ablation} on BBC-AD with gated fusion and all three inputs. Calib.: stream calibration. Mod.: rank of the cue-guided modulation map. A dash denotes no modulation. The last row is the full model.}
\centering
\resizebox{\linewidth}{!}{%
\begin{tabular}{cccccc}
\toprule
 & & \multicolumn{3}{c}{mAP} & \\
\cmidrule(lr){3-5}
Calib. & Mod. & @0.3 & @0.5 & avg & F1 avg \\
\midrule
\xmark & -- & 47.0{\scriptsize$\pm$1.1} & 26.1{\scriptsize$\pm$0.8} & 44.9{\scriptsize$\pm$1.1} & 49.8{\scriptsize$\pm$0.6}\\
\cmark & -- & 47.0{\scriptsize$\pm$1.1} & 26.0{\scriptsize$\pm$0.9} & 44.9{\scriptsize$\pm$0.8} & 49.9{\scriptsize$\pm$1.0} \\
\hline
\xmark & full & 47.6{\scriptsize$\pm$1.6} & \textbf{26.6}{\scriptsize$\pm$1.3} & 45.2{\scriptsize$\pm$1.3} & 50.1{\scriptsize$\pm$1.3} \\
\cmark & full & 46.8{\scriptsize$\pm$1.1} & 25.7{\scriptsize$\pm$2.1} & 44.9{\scriptsize$\pm$1.3} & 50.5{\scriptsize$\pm$0.5} \\
\hline
\xmark & 16 & \textbf{48.2}{\scriptsize$\pm$1.5} & 26.4{\scriptsize$\pm$1.7} & 45.5{\scriptsize$\pm$1.4} & 50.4{\scriptsize$\pm$1.3} \\
\cmark & 16 & \textbf{48.2}{\scriptsize$\pm$1.1} & 25.9{\scriptsize$\pm$1.1} & \textbf{45.9}{\scriptsize$\pm$0.8} & \textbf{51.2}{\scriptsize$\pm$0.9}\\
\bottomrule
\end{tabular}}
\label{tab:cuealign}
\end{table}

\cref{tab:cuealign} shows that the full CueAlign configuration gives the best results. Calibration alone has negligible effect, while full-rank modulation provides little benefit and remains within 0.3 average mAP of no modulation. In contrast, rank-16 modulation improves average mAP to 45.8 and F1 to 51.2. The low-rank bottleneck suggests that the binary speech-gap cue benefits from constrained modulation: rather than learning an independent transformation for every feature dimension, it captures a smaller set of shared feature adjustments, reducing the capacity to fit noise in the cue. Calibration further improves the rank-16 model, indicating that comparable feature scales help these constrained modulations transfer across streams. We ablate alternative fusion mechanisms alongside CueAlign in the Appendix.

\begin{table}[h]
\caption{\textbf{Input modalities.} A: BEATs audio, V: DINOv3 vision, G: speech gaps.}
\centering
\resizebox{\linewidth}{!}{%
\begin{tabular}{cccccccc}
\toprule
 & & & \multicolumn{3}{c}{mAP} & \multicolumn{2}{c}{F1} \\
\cmidrule(lr){4-6}\cmidrule(lr){7-8}
A & V & G & @0.3 & @0.5 & avg & @0.5 & avg \\
\midrule
\cmark & \cmark & \xmark & 44.7{\scriptsize$\pm$0.5} & 24.4{\scriptsize$\pm$0.5} & 42.7{\scriptsize$\pm$0.5} & 34.3{\scriptsize$\pm$0.2} & 47.9{\scriptsize$\pm$0.8} \\
\cmark & \xmark & \cmark & 44.0{\scriptsize$\pm$1.9} & 25.1{\scriptsize$\pm$2.5} & 42.2{\scriptsize$\pm$1.8} & 34.3{\scriptsize$\pm$2.3} & 48.8{\scriptsize$\pm$1.0} \\
\xmark & \cmark & \cmark & 42.7{\scriptsize$\pm$1.8} & 21.8{\scriptsize$\pm$1.3} & 40.9{\scriptsize$\pm$0.9} & 33.0{\scriptsize$\pm$0.9} & 48.5{\scriptsize$\pm$0.7} \\
\midrule
\cmark & \cmark & \cmark & \textbf{48.2}{\scriptsize$\pm$1.1} & \textbf{25.9}{\scriptsize$\pm$1.1} & \textbf{45.9}{\scriptsize$\pm$0.8} & \textbf{35.9}{\scriptsize$\pm$0.6} & \textbf{51.2}{\scriptsize$\pm$0.9} \\
\bottomrule
\end{tabular}}
\label{tab:modalities}
\end{table}

The modality ablation in \cref{tab:modalities} shows that all three inputs are complementary. Removing audio or vision reduces average mAP by 4.9 and 3.6 points, respectively, while removing the gap cue reduces it by 3.1 points. The full model therefore performs best across all metrics, with the gap cue providing a consistent gain with both content streams.

\subsection{Qualitative Results}

\cref{fig:qualitative} shows 90 seconds of a test drama alongside each method's predictions. This window contains three short gaps of 2--3\,s that the human describer left empty. Both Mamba-TADL and ActionFormer correctly leave these gaps undescribed, while AutoAD~II incorrectly describes the gap at 17:02. Where a short gap is described, the description also occupies only part of it, as in the 2\,s description within the 4.7\,s gap at 16:51, whereas AutoAD~II misplaces the descriptions within these gaps. Finally, the 18.2\,s gap at 17:35 contains two ground-truth descriptions. AutoAD~II places only one description per gap, and ActionFormer predicts a single 11\,s interval that matches neither, while Mamba-TADL successfully localizes only the first. Separating consecutive descriptions within a long gap therefore remains a source of error for Mamba-TADL.
\vspace{-0.3cm}

\section{Conclusion}

\vspace{-0.1cm}
We introduced \textbf{Mamba-TADL}, a long-context detector for temporal AD localization in full-length programs, and \textbf{BBC-AD}, a large-scale benchmark with professionally authored, broadcast-timed descriptions for evaluating long-form AD localization. Mamba-TADL jointly models audio, vision, and speech-gap cues, enabling program-level inference with linear-time complexity. Experiments show that long-range context improves localization on full programs, while CueAlign effectively integrates dialogue structure with content features. The complementarity of all three modalities demonstrates that AD localization cannot be reduced to identifying speech gaps alone. Mamba-TADL provides a foundation for systems to first determine where AD should occur and then generate descriptions.

\newpage
\section*{LLM Usage Statement} Claude Opus and Grok, accessed through the Cursor IDE as well as ChatGPT were used in the preparation of this manuscript solely to assist with drafting and language editing, including improving wording, grammar, clarity and readability, as well as providing support with manuscript formatting. It was not used to generate or validate the scientific contributions, design experiments, analyze experimental results or draw scientific conclusions. Claude Opus 5.5 in particular was also used to assist in the re-implementation of existing models that do not provide open-source code. All technical content, methodological decisions, experimental design, implementation, analysis and conclusions were produced and verified by the authors, who take full responsibility for the content of this work. 
{
    \small
    \bibliographystyle{ieeenat_fullname}
    \bibliography{main}

@String(CVPR= {IEEE Conf. Comput. Vis. Pattern Recog.})

@String(ICCV= {Int. Conf. Comput. Vis.})

@String(ICME = {Int. Conf. Multimedia and Expo})

@String(ICLR = {Int. Conf. Learn. Represent.})

@String(AAAI = {AAAI})

@String(CVPR  = {CVPR})

@String(ICCV  = {ICCV})

@String(ICME  =	{ICME})

@String(ICLR  = {ICLR})

@inproceedings{han2023autoad,
  title={Autoad: Movie description in context},
  author={Han, Tengda and Bain, Max and Nagrani, Arsha and Varol, G{\"u}l and Xie, Weidi and Zisserman, Andrew},
  booktitle={2023 IEEE/CVF Conference on Computer Vision and Pattern Recognition (CVPR)},
  pages={18930--18940},
  year={2023},
  organization={IEEE}
}

@inproceedings{han2024autoad,
  title={Autoad {III}: The prequel--back to the pixels},
  author={Han, Tengda and Bain, Max and Nagrani, Arsha and Varol, G{\"u}l and Xie, Weidi and Zisserman, Andrew},
  booktitle={2024 IEEE/CVF Conference on Computer Vision and Pattern Recognition (CVPR)},
  pages={18164--18174},
  year={2024},
  organization={IEEE}
}

@inproceedings{zhou2024streaming,
  title={Streaming dense video captioning},
  author={Zhou, Xingyi and Arnab, Anurag and Buch, Shyamal and Yan, Shen and Myers, Austin and Xiong, Xuehan and Nagrani, Arsha and Schmid, Cordelia},
  booktitle={2024 IEEE/CVF Conference on Computer Vision and Pattern Recognition (CVPR)},
  pages={18243--18252},
  year={2024},
  organization={IEEE}
}

@inproceedings{wang2021toward,
  title={Toward automatic audio description generation for accessible videos},
  author={Wang, Yujia and Liang, Wei and Huang, Haikun and Zhang, Yongqi and Li, Dingzeyu and Yu, Lap-Fai},
  booktitle={Proceedings of the 2021 CHI Conference on Human Factors in Computing Systems},
  pages={1--12},
  year={2021}
}

@article{ye2025focusedad,
  title={Focused{AD}: Character-centric movie audio description},
  author={Ye, Xiaojun and Wang, Chun and Song, Yiren and Zhou, Sheng and Li, Liangcheng and Bu, Jiajun},
  journal={arXiv:2504.12157},
  year={2025}
}

@inproceedings{zhang2024mm,
  title={Mm-narrator: Narrating long-form videos with multimodal in-context learning},
  author={Zhang, Chaoyi and Lin, Kevin and Yang, Zhengyuan and Wang, Jianfeng and Li, Linjie and Lin, Chung-Ching and Liu, Zicheng and Wang, Lijuan},
  booktitle={2024 IEEE/CVF Conference on Computer Vision and Pattern Recognition (CVPR)},
  pages={13647--13657},
  year={2024},
  organization={IEEE}
}

@inproceedings{fang2025distinctad,
  title={Distinct{AD}: Distinctive audio description generation in contexts},
  author={Fang, Bo and Wu, Wenhao and Wu, Qiangqiang and Song, Yuxin and Chan, Antoni B},
  booktitle={2025 IEEE/CVF Conference on Computer Vision and Pattern Recognition (CVPR)},
  pages={13571--13581},
  year={2025},
  organization={IEEE}
}

@inproceedings{park2020identity,
  title={Identity-aware multi-sentence video description},
  author={Park, Jae Sung and Darrell, Trevor and Rohrbach, Anna},
  booktitle={European Conference on Computer Vision},
  pages={360--378},
  year={2020},
  organization={Springer}
}

@inproceedings{raajesh2024micap,
  title={Micap: A unified model for identity-aware movie descriptions},
  author={Raajesh, Haran and Desanur, Naveen Reddy and Khan, Zeeshan and Tapaswi, Makarand},
  booktitle={2024 IEEE/CVF Conference on Computer Vision and Pattern Recognition (CVPR)},
  pages={14011--14021},
  year={2024},
  organization={IEEE}
}

@article{gupta2026visual,
  title={From Visual Cues to Spoken Narration: Rethinking Audio Description},
  author={Gupta, Akshita and Arora, Aditya and Tombari, Federico and Rohrbach, Marcus and Rohrbach, Anna},
  journal={arXiv:2609.01725},
  year={2026}
}

@article{sterner2026and,
  title={What, When, and How: Audio Description as Constrained Global Optimization},
  author={Sterner, Igor and Lapata, Mirella and Lascarides, Alex and Keller, Frank},
  journal={arXiv:2609.30121},
  year={2026}
}

@article{khandelwal2025more,
  title={More than a Moment: Towards Coherent Sequences of Audio Descriptions},
  author={Khandelwal, Eshika and Xie, Junyu and Han, Tengda and Bain, Max and Nagrani, Arsha and Zisserman, Andrew and Varol, G{\"u}l and Tapaswi, Makarand},
  journal={arXiv:2510.25440},
  year={2025}
}

@misc{wcag21,
  author       = {{World Wide Web Consortium}},
  title        = {{Web Content Accessibility Guidelines (WCAG) 2.1}},
  year         = {2025},
  howpublished = {\url{https://www.w3.org/TR/WCAG21/}},
  note         = {W3C Recommendation, 06 May 2025},
}

@misc{ofcom_access_services,
  author      = {{Ofcom}},
  title       = {{Ofcom's Guidelines on Providing Television and On-Demand Access Services}},
  institution = {Ofcom},
  year        = {2025},
  howpublished = {\url{https://www.ofcom.org.uk/siteassets/resources/documents/tv-radio-and-on-demand/broadcast-codes/other-codes/ofcoms-guidelines-on-providing-tv-and-on-demand-access-services.pdf}}
}

@inproceedings{han2023autoad2,
  title={AutoAD {II}: The sequel--who, when, and what in movie audio description},
  author={Han, Tengda and Bain, Max and Nagrani, Arsha and Varol, G{\"u}l and Xie, Weidi and Zisserman, Andrew},
  booktitle={2023 IEEE/CVF International Conference on Computer Vision (ICCV)},
  pages={13599--13609},
  year={2023},
  organization={IEEE}
}

@inproceedings{li2024videomamba,
  title={Videomamba: State space model for efficient video understanding},
  author={Li, Kunchang and Li, Xinhao and Wang, Yi and He, Yinan and Wang, Yali and Wang, Limin and Qiao, Yu},
  booktitle={European Conference on Computer Vision},
  pages={237--255},
  year={2024},
  organization={Springer}
}

@inproceedings{ren2025vamba,
  title={Vamba: Understanding hour-long videos with hybrid mamba-transformers},
  author={Ren, Weiming and Ma, Wentao and Yang, Huan and Wei, Cong and Zhang, Ge and Chen, Wenhu},
  booktitle={2025 IEEE/CVF International Conference on Computer Vision (ICCV)},
  pages={21197--21208},
  year={2025},
  organization={IEEE}
}

@inproceedings{zhang2025eav,
  title={{EAV}-mamba: Efficient audio-visual representation learning for weakly-supervised temporal action localization},
  author={Zhang, Quan and Fang, Jinwei and Qi, Yuxin and Wan, Mingyang and Ma, Guojun and Zhang, Ke and Yuan, Chun},
  booktitle={2025 IEEE International Conference on Multimedia and Expo (ICME)},
  pages={1--6},
  year={2025},
  organization={IEEE}
}

@inproceedings{lee2025now,
  title={Now you see me: Context-aware automatic audio description},
  author={Lee, Seon-Ho and Wang, Jue and Fan, David and Zhang, Zhikang and Liu, Linda and Hao, Xiang and Bhat, Vimal and Li, Xinyu},
  booktitle={2025 IEEE/CVF Winter Conference on Applications of Computer Vision (WACV)},
  pages={5530--5539},
  year={2025},
  organization={IEEE}
}

@inproceedings{park2025narrad,
  title={Narr{AD}: Automatic generation of audio descriptions for movies with rich narrative context},
  author={Park, Jaehyeong and Ye, Junchel and Lee, Seungkook and Ka, Hyun W and Han, Dongsu},
  booktitle={Proceedings of the Winter Conference on Applications of Computer Vision},
  pages={409--419},
  year={2025}
}

@inproceedings{hahm2026storyteller,
  title={Story{T}eller: Training-Free Narrative Grounding for Long-Form Audio Description},
  author={Hahm, Seung Hyun and Dinh, Minh T and Jin, SouYoung},
  booktitle={European Conference on Computer Vision},
  pages={22--40},
  year={2026},
  organization={Springer}
}

@article{spravil2026strad,
  title={Str{AD}: A Streaming Method and Benchmark for Audio Description Generation for Long-form Videos},
  author={Spravil, Julian and Houben, Sebastian and Behnke, Sven},
  journal={arXiv:2608.12549},
  year={2026}
}

@inproceedings{xu2026timeviper,
  title={TimeViper: A hybrid mamba-transformer vision-language model for efficient long video understanding},
  author={Xu, Boshen and Xiao, Zihan and Li, Jiaze and Ju, Jianzhong and Luo, Zhenbo and Luan, Jian and Jin, Qin},
  booktitle={Proceedings of the IEEE/CVF Conference on Computer Vision and Pattern Recognition},
  pages={40479--40493},
  year={2026}
}

@article{wu2024longvideobench,
  title={Longvideobench: A benchmark for long-context interleaved video-language understanding},
  author={Wu, Haoning and Li, Dongxu and Chen, Bei and Li, Junnan},
  journal={Advances in Neural Information Processing Systems},
  volume={37},
  pages={28828--28857},
  year={2024}
}

@article{deganutti2025dante,
  title={{DANTE-AD}: Dual-Vision Attention Network for Long-Term Audio Description},
  author={Deganutti, Adrienne and Hadfield, Simon and Gilbert, Andrew},
  journal={arXiv:2503.24096},
  year={2025}
}

@inproceedings{sterner2026reframed,
  title={{REFRAMED}: Towards Realistic Audio Description Generation for Movies},
  author={Igor Sterner and Mirella Lapata and Alex Lascarides and Frank Keller},
  booktitle={Third Conference on Language Modeling},
  year={2026},
  url={https://openreview.net/forum?id=8VyU9qy4Vy}
}

@inproceedings{zhang2022actionformer,
  title={Actionformer: Localizing moments of actions with transformers},
  author={Zhang, Chen-Lin and Wu, Jianxin and Li, Yin},
  booktitle={European Conference on Computer Vision},
  pages={492--510},
  year={2022},
  organization={Springer}
}

@article{chen2026video,
  title={Video {M}amba {S}uite: State Space Model as a Versatile Alternative for Video Understanding},
  author={Chen, Guo and Huang, Yifei and Xu, Jilan and Pei, Baoqi and Wang, Jiahao and Chen, Zhe and Li, Zhiqi and Lu, Tong and Wang, Limin},
  journal={International Journal of Computer Vision},
  volume={134},
  number={1},
  pages={20},
  year={2026},
  publisher={Springer}
}

@article{gu2023mamba,
  title={Mamba: Linear-time sequence modeling with selective state spaces},
  author={Gu, Albert and Dao, Tri},
  journal={arXiv:2312.00752},
  year={2023}
}

@inproceedings{tian2019fcos,
  title={Fcos: Fully convolutional one-stage object detection},
  author={Tian, Zhi and Shen, Chunhua and Chen, Hao and He, Tong},
  booktitle={2019 IEEE/CVF International Conference on Computer Vision (ICCV)},
  pages={9626--9635},
  year={2019},
  organization={Ieee}
}

@misc{bbcavs10k,
  author       = {{BBC}},
  title        = {{BBCAVS:10k Dataset}},
  year         = {2021},
  howpublished = {\url{https://github.com/bbc/dsrp_bbcavs10k_distribution}},
  note         = {BBC Data Science Research Partnership},
}

@inproceedings{dong2026moving,
  title={Moving Beyond More Views: Redundancy-Aware Ego--Exo Fusion for Proficiency Estimation},
  author={Dong, Xu and Li, Wanqing and Adeyemi-Ejeye, Anthony and Gilbert, Andrew},
  booktitle={European Conference on Computer Vision},
  pages={91--109},
  year={2026},
  organization={Springer}
}

@article{team2024chameleon,
  title={Chameleon: Mixed-modal early-fusion foundation models},
  author={Team, Chameleon},
  journal={arXiv:2405.09818},
  year={2024}
}

@article{oriane2026dinov3,
  title={Dinov3},
  author={Oriane, Sim{\'e}oni and Maximilian, Seitzer and Federico, Baldassarre and Maxime, Oquab and Cijo, Jose and Vasil, Khalidov and Marc, Szafraniec and Seungeun, Yi and Micha{\"e}l, Ramamonjisoa and Francisco, Massa and others},
  journal={Transactions on Machine Learning Research},
  year={2026}
}

@InProceedings{beats,
  title = 	 {{BEAT}s: Audio Pre-Training with Acoustic Tokenizers},
  author =       {Chen, Sanyuan and Wu, Yu and Wang, Chengyi and Liu, Shujie and Tompkins, Daniel and Chen, Zhuo and Che, Wanxiang and Yu, Xiangzhan and Wei, Furu},
  booktitle = 	 {Proceedings of the 40th International Conference on Machine Learning},
  pages = 	 {5178--5193},
  year = 	 {2023},
  editor = 	 {Krause, Andreas and Brunskill, Emma and Cho, Kyunghyun and Engelhardt, Barbara and Sabato, Sivan and Scarlett, Jonathan},
  volume = 	 {202},
  series = 	 {Proceedings of Machine Learning Research},
  month = 	 {23--29 Jul},
  publisher =    {PMLR}
}

@inproceedings{perez2018film,
  title={Fi{LM}: Visual reasoning with a general conditioning layer},
  author={Perez, Ethan and Strub, Florian and De Vries, Harm and Dumoulin, Vincent and Courville, Aaron},
  booktitle={Proceedings of the AAAI Conference on Artificial Intelligence},
  volume={32},
  number={1},
  year={2018}
}

@article{alayrac2022flamingo,
  title={Flamingo: a visual language model for few-shot learning},
  author={Alayrac, Jean-Baptiste and Donahue, Jeff and Luc, Pauline and Miech, Antoine and Barr, Iain and Hasson, Yana and Lenc, Karel and Mensch, Arthur and Millican, Katherine and Reynolds, Malcolm and others},
  journal={Advances in Neural Information Processing Systems},
  volume={35},
  pages={23716--23736},
  year={2022}
}

@inproceedings{jang2017categorical,
  title={Categorical Reparameterization with Gumbel-Softmax},
  author={Jang, Eric and Gu, Shixiang and Poole, Ben},
  booktitle={International Conference on Learning Representations (ICLR)},
  year={2017},
  url={https://openreview.net/forum?id=rkE3y85ee}
}

@article{rahmaniboldaji2026sub,
      title={Sub-actions in Action: Text-Guided Hand-Role Alignment for Sub-Action Recognition}, 
      author={Sadegh Rahmaniboldaji and Filip Rybansky and Quoc Vuong and Frank Guerin and Andrew Gilbert},
      year={2026},
      journal={arXiv:2611.16056},
      eprint={2611.16056},
      archivePrefix={arXiv},
      primaryClass={cs.CV},
      url={https://arxiv.org/abs/2611.16056%7D}, 
}
}

\clearpage
\setcounter{page}{1}
\maketitlesupplementary

\begin{strip}
  \centering
  \includegraphics[width=\linewidth]{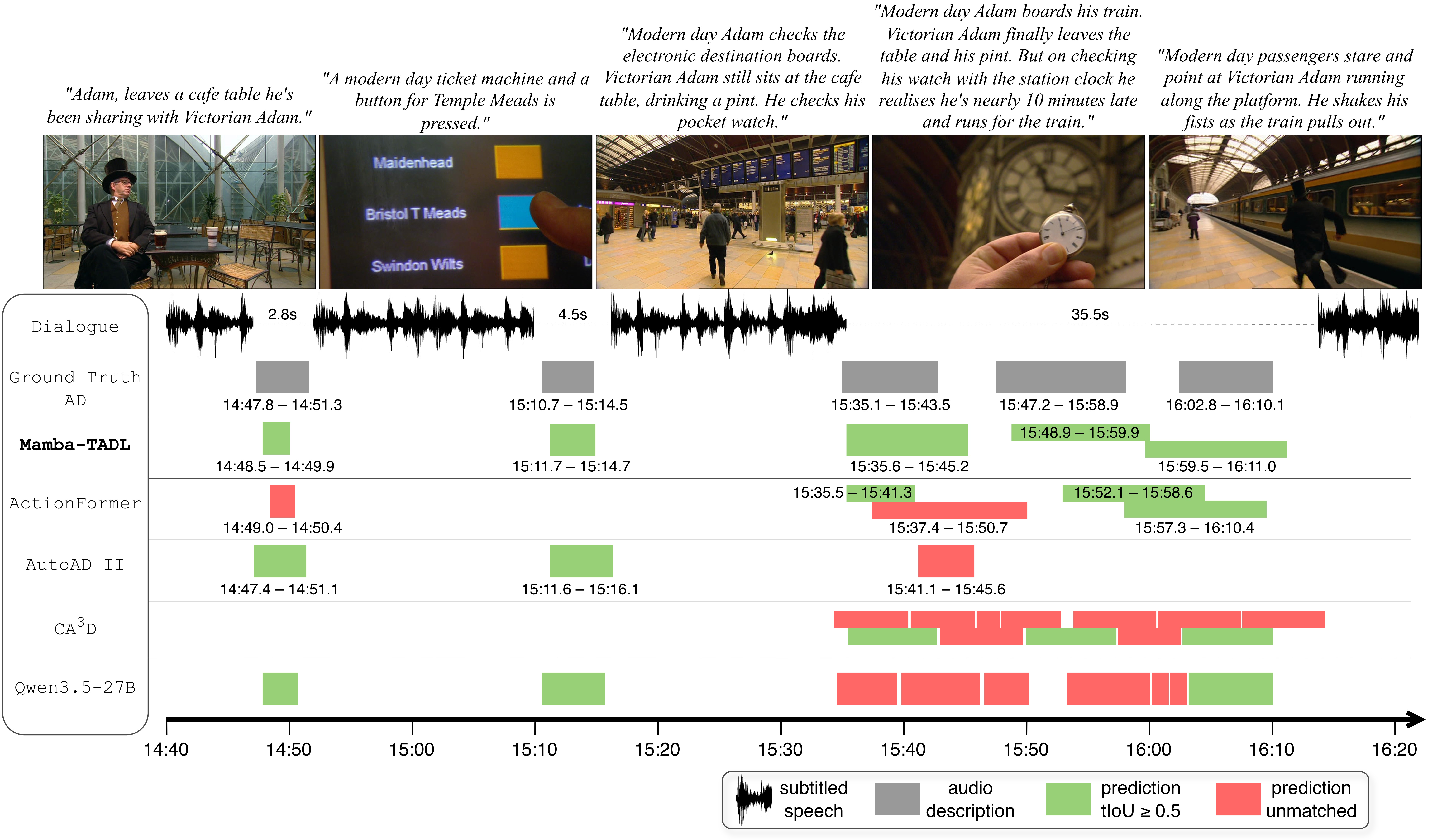}
  \captionof{figure}{\textbf{Qualitative results on a ``factual" genre program.} Approximately two minutes (14:40--16:20) of a test BBC-AD history documentary comparing the ground-truth AD localizations with our method Mamba-TADL (V+A+G), ActionFormer (V+A), AutoAD~II TFM (V+G), CA$^3$D (V+A) and Qwen3.5 (V+subtitles).}
\label{fig:qualitative-sup}
\end{strip}

\section{Additional Qualitative Results}

\begin{figure*}[t]
  \centering
  \includegraphics[width=\linewidth]{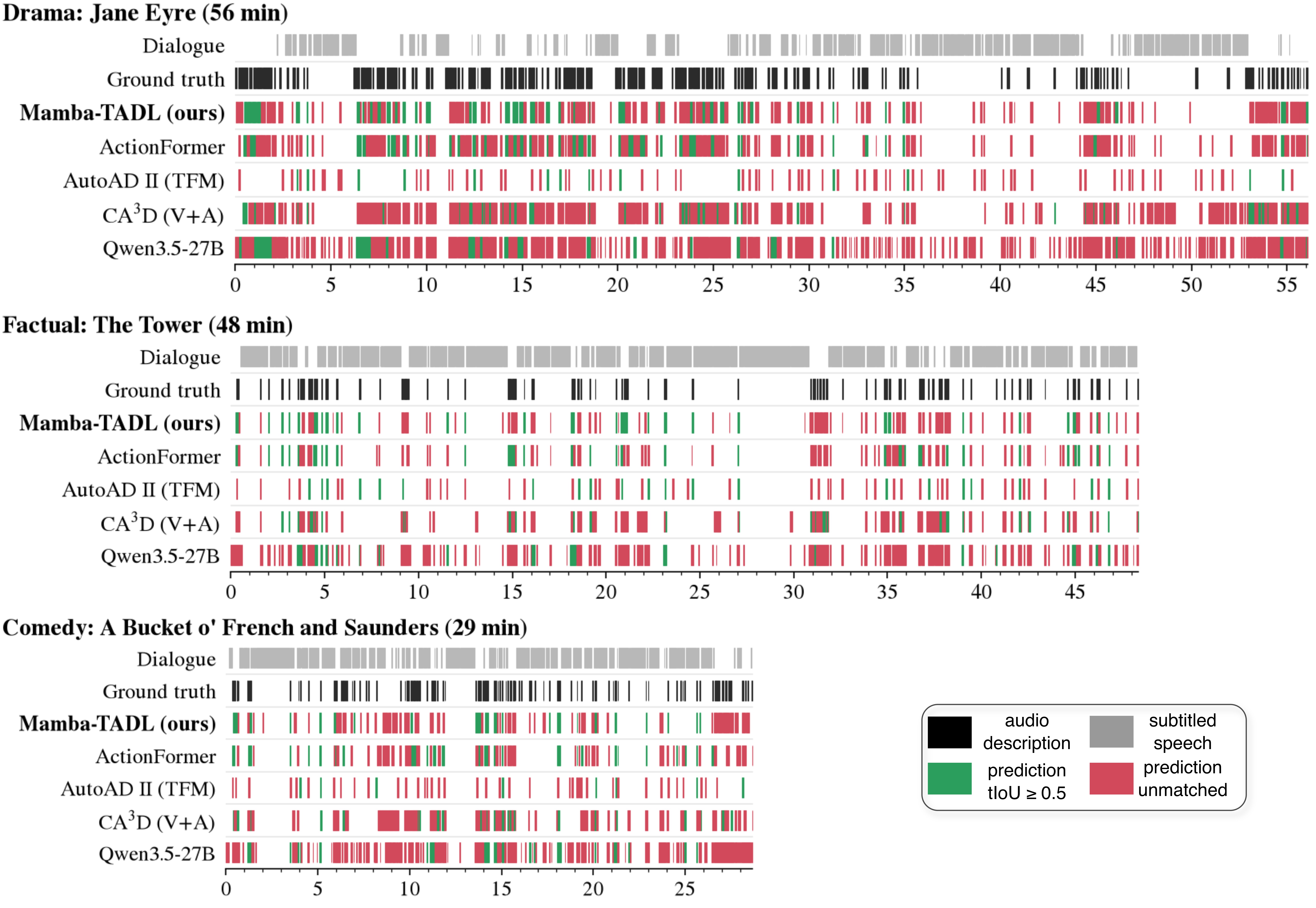}
\caption{\textbf{Complete test programs, one per genre.} Each panel is one BBC-AD test program on a common minute scale. The program of each genre is the one on which Mamba-TADL's F1 at tIoU 0.5 is the genre median (the lower median for the four comedies), so the panels are neither the best nor the worst case.}
\label{fig:barcode}
\end{figure*}

The main paper shows one two-minute drama excerpt with three methods (\cref{fig:qualitative}). Here we extend the comparison to all five methods, to a second genre, and to complete programs, to show that the behaviors seen there are not specific to a single excerpt.

\Cref{fig:qualitative-sup} compares various AD localization methods on a factual program. Across five descriptions, Mamba-TADL matches all five predictions, compared with three for ActionFormer, two for AutoAD~II, and three for CA$^3$D and Qwen. The 35.5\,s pause contains three descriptions separated by short gaps, all recovered by Mamba-TADL and ActionFormer; AutoAD~II predicts one mean-duration interval, CA$^3$D produces twelve overlapping fixed-length candidates, and Qwen divides the pause into seven consecutive intervals, matching only the last. This illustrates the advantage of endpoint regression for recovering multiple descriptions within a single long pause.

\Cref{fig:barcode} draws three complete test programs, one per genre, and \cref{tab:programme_barcode} scores them. At tIoU 0.5 most predictions of every method stay unmatched, so the colors in the figure matter less than the density and position of the bars. The order of the methods by F1 follows \cref{tab:main}. The two detectors that regress endpoints lead on every program, ActionFormer by a small margin on the comedy, and AutoAD~II and Qwen trail on the two denser programs.

\begin{table}[t]
\caption{\textbf{Scores on the programs of \cref{fig:barcode}}. F1: one-to-one matching at tIoU 0.5 over the whole program. /min: descriptions (Describer) or committed predictions per minute.}
\centering
\resizebox{\linewidth}{!}{%
\begin{tabular}{lcccccc}
\toprule
 & \multicolumn{2}{c}{Drama} & \multicolumn{2}{c}{Comedy} & \multicolumn{2}{c}{Factual} \\
\cmidrule(lr){2-3}\cmidrule(lr){4-5}\cmidrule(lr){6-7}
Method & F1 & /min & F1 & /min & F1 & /min \\
\midrule
Describer & -- & 2.66 & -- & 2.89 & -- & 1.51 \\
\midrule
ActionFormer & 0.26 & 3.16 & 0.33 & 2.44 & 0.37 & 1.92 \\
AutoAD~II \scriptsize(TFM) & 0.12 & 1.57 & 0.12 & 1.67 & 0.30 & 1.36 \\
CA$^{3}$D \scriptsize(V+A) & 0.20 & 8.81 & 0.26 & 5.44 & 0.30 & 3.70 \\
Qwen3.5-27B & 0.11 & 4.60 & 0.19 & 4.29 & 0.18 & 2.69 \\
Mamba-TADL (ours) & 0.28 & 3.26 & 0.29 & 2.69 & 0.37 & 1.94 \\
\bottomrule
\end{tabular}}
\label{tab:programme_barcode}
\end{table}

The rate at which each method commits separates the methods more clearly than F1. Mamba-TADL and ActionFormer commit more on the drama and the comedy than on the factual program, as the describer does, and stay within about 30\% of the describer's rate, so how much they describe follows the program. AutoAD~II commits at nearly the same rate on all three, because the number of gaps, not the content, sets how many descriptions it can place: on the two dense programs it commits about 40\% fewer intervals than there are descriptions. CA$^3$D commits two to three times as many intervals as there are descriptions, because overlapping candidates clear its threshold together; on the drama they merge into the long red blocks of the figure. Qwen commits 1.5 to 1.8 times the describer's rate on every program, including the factual one, where the describer is sparse. \Cref{fig:barcode} also shows whether predictions fall in the same minutes as the describer's choices. On the drama, Mamba-TADL's bars thin out and cluster where the describer's do, while AutoAD~II and Qwen follow dialogue pauses rather than the describer's choices; for example, between 36--40\,min, where no descriptions occur, they commit 5 and 14 predictions respectively, against 3 for Mamba-TADL. On the factual program, where 99\% of descriptions fall within pauses of at least 2\,s, all methods except Qwen follow the describer reasonably well, while the sketch comedy is the exception, where Mamba-TADL follows the describer least closely. This suggests program-level context helps when description choices depend on more than dialogue structure, consistent with \cref{tab:seqlen}.

\section{Zero-Shot Prompting}

\begin{table*}[t]
\caption{Comparison of \textbf{Qwen3.5-27B} against the baseline and our Mamba-TADL method on the BBC-AD test split. A: audio, V: video, G: speech gaps, subs: dialogue subtitles, prompt: instruction given to Qwen. avg is the mean over tIoU 0.1--0.5. Gap id.: gap identification on ROC-AUC of 2--5\,s gaps. The Baseline places one description in every speech gap of at least $k$\,s.}
\centering
\small
\resizebox{\linewidth}{!}{%
\begin{tabular}{lcccccccc}
\toprule
 & & \multicolumn{3}{c}{mAP} & \multicolumn{3}{c}{F1} & Gap id. \\
\cmidrule(lr){3-5}\cmidrule(lr){6-8}\cmidrule(lr){9-9}
Method & Input & @0.3 & @0.5 & avg & @0.3 & @0.5 & avg & ROC-AUC \\
\midrule
Baseline $(k=1\,s)$ & G & 15.86 & 3.65 & 16.46 & 29.53 & 14.41 & 28.30 & 72.29 \\
\midrule
Qwen (0-shot) & V+subs.+prompt& 17.2{\scriptsize$\pm$0.9} & 4.2{\scriptsize$\pm$0.3} & 17.2{\scriptsize$\pm$0.7} & 36.0{\scriptsize$\pm$0.8} & 17.8{\scriptsize$\pm$0.8} & 34.5{\scriptsize$\pm$0.7} & 50.6{\scriptsize$\pm$1.2} \\
Mamba-TADL (ours) & V + A + G & \textbf{48.2}{\scriptsize$\pm$1.1} & \textbf{25.9}{\scriptsize$\pm$1.1} & \textbf{45.9}{\scriptsize$\pm$0.8} & \textbf{53.3}{\scriptsize$\pm$1.1} & \textbf{35.9}{\scriptsize$\pm$0.6} & \textbf{51.2}{\scriptsize$\pm$0.9} & \textbf{77.2}{\scriptsize$\pm$1.2} \\
\bottomrule
\end{tabular}}
\label{tab:qwen}
\end{table*}

Large vision-language models are increasingly used to write AD end-to-end, which requires them to decide implicitly where to describe. We include Qwen3.5 to test whether such a model, given the video and the dialogue, can localize AD without task-specific training. We run the zero-shot approach on Qwen3.5-27B, with frozen FP8 weights and the prompting procedure from REFRAMED~\cite{sterner2026reframed}. We discard generated description text for this baseline and score only the predicted timestamps.

Each of the 20 BBC-AD test programs is divided into non-overlapping 4\,min chunks, with a shorter final remainder retained unless below 1\,s. Each chunk is one request containing video, dialogue subtitles, and instructions. Video is sampled at 1\,fps from the recording, using the same decoded, deinterlaced $768{\times}432$ frames as the feature extractors; the processor fits each chunk into a 49-million-pixel budget (approximately 24{,}000 vision tokens). Subtitles are shifted to the video timeline using the same offset as the detector speech stream. The prompt lists the complement of speech within the chunk as gaps of at least 1\,s, with times relative to the chunk start.

\Cref{tab:qwen} shows that zero-shot Qwen3.5-27B is comparable to the baseline. It does not reliably select suitable gaps: ROC-AUC for 2--5\,s gaps is near chance. Although the prompt provides both video and dialogue, it excludes the soundtrack, which is sufficient for Mamba-TADL to reach an average mAP of 41.1.

\section{Fusion Method Ablation}

The gated fusion of \cref{subsec:fusion-method} is a design choice. This section tests whether it is needed by replacing the fusion block, with and without CueAlign. The model in \cref{tab:main} combines the three CueAlign outputs with the gated fusion of \cref{subsec:fusion-method}. \Cref{tab:fusion} replaces that block with concatenation and with pairwise cross-attention, each trained with CueAlign removed and with the full CueAlign of \cref{tab:cuealign}.

\begin{table}[h]
\caption{\textbf{Fusion mechanisms} on BBC-AD. avg is the mean over tIoU 0.1--0.5, mean\,$\pm$\,std over five seeds. The gated row with CueAlign is the model of \cref{tab:main}.}
\centering
\resizebox{\linewidth}{!}{%
\begin{tabular}{lcccc}
\toprule
 & \multicolumn{2}{c}{w/o CueAlign} & \multicolumn{2}{c}{w/ CueAlign} \\
\cmidrule(lr){2-3}\cmidrule(lr){4-5}
Fusion & mAP avg & F1 avg & mAP avg & F1 avg \\
\midrule
Concatenation & \textbf{44.9}{\scriptsize$\pm$1.8} & \textbf{50.7}{\scriptsize$\pm$1.1} & 44.7{\scriptsize$\pm$1.2} & 49.5{\scriptsize$\pm$1.1} \\
Cross-attention & 44.4{\scriptsize$\pm$0.8} & 49.9{\scriptsize$\pm$0.7} & 44.7{\scriptsize$\pm$0.9} & 49.5{\scriptsize$\pm$0.3} \\
Gated (ours) & \textbf{44.9}{\scriptsize$\pm$1.1} & 49.8{\scriptsize$\pm$0.6} & \textbf{45.9}{\scriptsize$\pm$0.8} & \textbf{51.2}{\scriptsize$\pm$0.9} \\
\bottomrule
\end{tabular}}
\label{tab:fusion}
\end{table}

Without CueAlign, fusion choice makes little difference: the three methods are within 0.5 average mAP and 0.9 average F1, and concatenation achieves the highest average F1. CueAlign changes this only for gated fusion, which improves by 1.0 average mAP and 1.4 average F1 to become the best configuration, while concatenation and cross-attention show no improvement. This suggests that CueAlign and gated fusion are complementary: CueAlign makes the audio and visual features dialogue-dependent, while the gated fusion can then adjust their relative contributions for each window; a fixed concatenation or local cross-attention does not provide the same benefit.

\section{Computational Cost}

\begin{figure}[h]
  \centering
  \includegraphics[width=\linewidth]{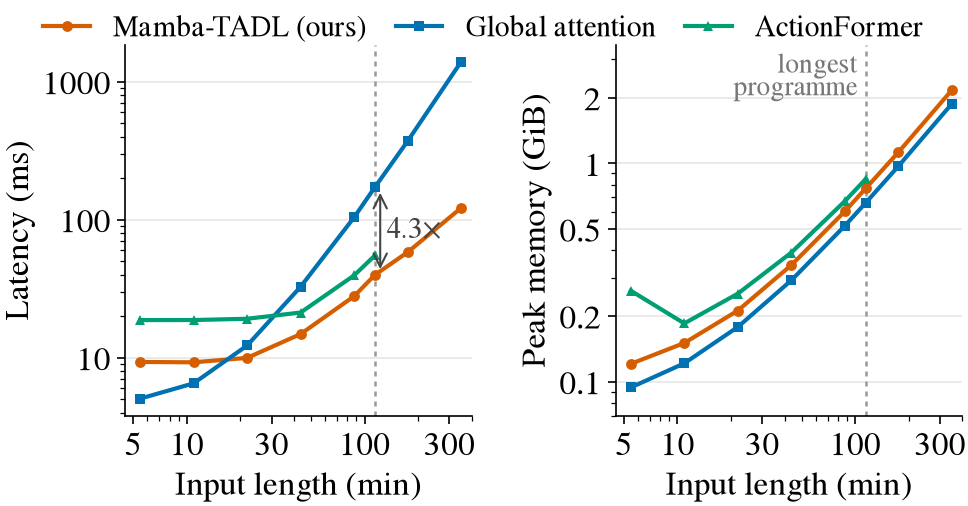}
\caption{\textbf{Inference cost.} Median latency (left) and peak allocated GPU memory, weights included (right), of one forward pass against input length (0.32\,s per token). Measured on one GeForce RTX 4090 in fp32 at batch size 1. Latency is the network forward pass on features already on the GPU. The dotted line marks the longest BBC-AD program (20.6k tokens, 110\,min). The rightmost point is 65.5k tokens (350\,min). Global attention is Mamba-TADL with every bidirectional Mamba block replaced by global multi-head self-attention (8 heads). ActionFormer's point buffer ends at 24.5k tokens (131\,min).}
\label{fig:cost}
\end{figure}

Mamba-TADL processes each program in a single forward pass (\cref{tab:seqlen}). \Cref{fig:cost} shows that this full-program context is affordable in time and memory compared against ActionFormer~\cite{zhang2022actionformer} and a global-attention variant using the same heads and pyramid, as input length increases.

Processing the complete program in one forward pass does not make Mamba-TADL more memory-hungry than a detector with a bounded local context. Its peak memory is comparable to ActionFormer's across the range, and slightly lower at 45 min and above. At the longest BBC-AD program (110\,min), both use under 1\,GiB. Memory grows linearly with length for all three models, so full-program context adds little over local attention. Latency shows the benefit of linear-time sequence modeling: at 110 min, Mamba-TADL is 4.3\textsc{x} faster than global attention and also faster than ActionFormer, and the gap to global attention widens with length. Mamba-TADL's memory also stays within about 15\% of the global-attention variant, which gives every token a global receptive field (\cref{fig:receptive_field}). Mamba-TADL's full-program receptive field therefore costs about the same as local attention, and it scales to inputs well beyond the longest program in BBC-AD.

\section{Re-Implementation Details}

The AutoAD~II~\cite{han2023autoad2} and CA$^3$D~\cite{lee2025now} rows of \cref{tab:main} come from our reconstructions, because neither model was released as code. The details of what each paper specifies and what we had to reconstruct are given below.

\bigskip
\noindent \textbf{AutoAD II.}
AutoAD~II~\cite{han2023autoad2} predicts whether a dialogue pause should receive a description. We reconstruct both classifiers from the paper and train each over five seeds. Speech gaps are obtained as the complement of \texttt{pyannote/segmentation-3.0} speech regions within the annotated duration; we train on 2--6\,s gaps and select checkpoints by AP on 2--5\,s validation gaps. The visual TFM is a three-layer transformer over up to 32 CLIP ViT-B/32 frames at 5\,fps, with a CLS token and sinusoidal positional embeddings; the Visual+Duration variant replaces the final channel with gap duration. The second classifier is \texttt{bert-base-uncased} over 30\,s windows, combining time-tokenized WhisperX large-v2 transcripts with CLIP frames and VGGish audio features. We project visual and audio features into BERT's 768-dimensional space and assign them a separate token type. We follow the published training recipes, using AdamW with a learning rate of $10^{-4}$ and weight decay of 0.01. At inference, each pyannote gap of at least 2\,s receives one description using the Fill placement rule; 2--5\,s gaps are ranked by classifier probability and longer gaps by the duration rule. We use the same reconstruction for CMD-AD and REFRAMED.

\bigskip
\noindent \textbf{CA$^3$D.}
CA$^3$D~\cite{lee2025now} jointly trains a detector and captioner, but we reconstruct only its visual detector for localization, omitting the captioner, feature-suppression and language-guided refinement. Each input contains 64 context and 32 clip frames, producing $N(N+1)/2=528$ contiguous span candidates scored from their mean encoded features. The encoders use three S4 blocks (width 512, state size 64, dropout 0.2) and a 256-dimensional scoring MLP. For V+A, BEATs features are concatenated with CLIP features and projected to 512 dimensions before the encoders. We follow the published AdamW setup (batch size 128, learning rate $10^{-4}$, no weight decay), but train for 30 epochs and select the best validation mAP. Targets are tIoU with the ground-truth span, mapped from $[0.5,1]$ to $[0,1]$ and set to zero below 0.5, with focal loss ($\alpha=0.25,\gamma=2$). At inference, clips overlap by 75\%, each contributes its ten highest-scoring candidates, and greedy NMS at IoU 0.5 is applied. We evaluate the resulting ranked intervals using our mAP protocol rather than the paper's F1 at tIoU 0.1.

\end{document}